\documentclass[10pt,twocolumn,letterpaper]{article}
\usepackage{cvpr}
\def\confName{CVPR}
\def\confYear{2027}

\definecolor{cvprblue}{rgb}{0.21,0.49,0.74}
\usepackage[pagebackref,breaklinks,colorlinks,allcolors=cvprblue]{hyperref}
\usepackage{graphicx}
\usepackage{booktabs}

\newcounter{algline}

\title{Act like Humans: Building Proactive Response Ability of Video Multimodal Large Language Models via Training-free Information Estimation}

\author{
Bokai Lai$^{1}$, Yuqi Liu$^{1}$, Jiahao Zeng$^{1}$, Qiong Wu$^{1}$, Jun Peng$^{1}$, Chao Chang$^{2}$, Yiyi Zhou$^{1}$\thanks{Corresponding Author.}\\
$^{1}$ Key Laboratory of Multimedia Trusted Perception and Efficient Computing, \\
Ministry of Education of China, Xiamen University, 361005, P.R. China. \\
$^{2}$ National University of Defense Technology.\\
{\tt\small \{laibokai, liuyuqi, zengjiahao, qiong\}@stu.xmu.edu.cn}, 
\\
{\tt\small {\{pengjun, zhouyiyi\}@xmu.edu.cn, changchao@nudt.edu.cn}}
}

\begin{document}

\maketitle
\begin{abstract}
How to make \emph{multimodal large language models} (MLLMs) act like humans in online video interaction remains a daunting challenge, primarily due to their lack of \emph{proactive response} capability. In this paper, we propose a novel and plug-and-play approach for MLLMs, termed \emph{Cumulative Information based Active response} (\textbf{CIAct}). Motivated by human behaviors, CIAct formulates it as a problem of \emph{cumulative information estimation}, \emph{i.e.}, allowing the MLLM to respond to questions when it feels that sufficient relevant information has been accumulated. This definition not only allows CIAct to leverage existing lightweight vision-language models to help perceive query-related information, but also avoids the expensive MLLM-based video watching and dedicated SFT tuning. Moreover, CIAct is also equipped with a carefully designed memory replay scheme, helping it to cope with different online QA tasks efficiently, such as \emph{backward tracing}, \emph{real-time perception}, and \emph{forward active responding}. To validate CIAct, we apply it to two representative offline MLLMs and compare it with a set of proactive response models and methods on both online and offline benchmarks. The experimental results not only show that it outperforms existing methods on streaming benchmarks, e.g., +4.04\% on OVO-Bench, but also confirm its great benefits for existing offline MLLMs. For instance, CIAct helps LLaVA-OneVision save about 27\% of video-watching time on LVBench while obtaining a +1.3\% performance gain.
\textbf{Our code} is given in the \href{https://github.com/Karm233/CIAct}{\textcolor[rgb]{0,0.2,0.5}{CIAct}}.
\end{abstract}
\section{Introduction}
\label{sec:introduction}

For a year or two, great breakthroughs have been made by a set of \emph{multimodal large language models} (MLLMs) in a variety of image or video tasks~\citep{llava,llavaov,qwen3vl,llava-video,internvl,internvl25,flashsloth,zhou2019plenty,zhou2021trar}.
Although exhibiting strong capabilities in video understanding, existing MLLMs~\citep{llavaov,qwen2vl} still find it difficult to act like humans in online video interaction, \emph{i.e.}, answering questions based on continuously arriving video streams. This is mainly because most MLLMs are designed for offline video tasks~\citep{videochatgpt,videollama,videochat,videollava} and formulate video understanding as a multi-image-based QA prediction~\citep{llavaov,llava-video,qwen2vl,qwen25vl,internvl15}, thus requiring the complete input for instant inference.
In this case, most MLLMs lack a key capability termed \emph{proactive response}~\citep{videollmonline}, \emph{i.e.}, knowing when and what to answer given streaming videos, which, however, is critical for online video interactions.
\stepcounter{footnote}
\edef\offlineprotocolfn{\thefootnote}
\begin{figure}[t]
    \centering
    \includegraphics[width=0.85\columnwidth]{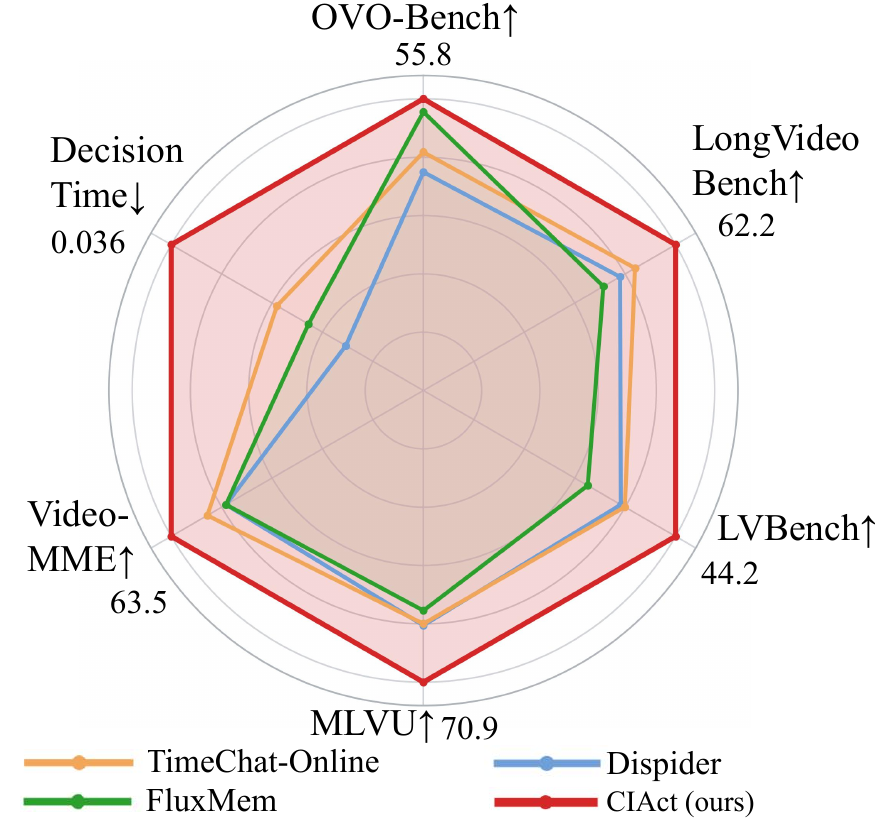}
    \caption[Illustration and comparison of the proposed CIAct.]{Comparison with existing proactive models and methods. CIAct not only achieves better performance than existing proactive response models on both streaming and offline\protect\hyperlink{fn:offline-protocol}{\textsuperscript{\offlineprotocolfn}} benchmarks, but also exhibits superior efficiency as a plug-and-play component for MLLMs.}
    \label{fig:motivation}
    \vspace{-1cc}
\end{figure}
\footnotetext[\value{footnote}]{\protect\hypertarget{fn:offline-protocol}{Evaluated using the proactive response protocol.}}

However, cultivating proactive response for existing MLLMs~\citep{videollmonline,dispider,streambridge,mmduet2,querystream,proactvl} remains challenging for two main reasons. Firstly, under online (streaming) settings, proactive response requires MLLMs to reason from incomplete observations and respond to users once answer cues are sufficient~\citep{progressive}. But in practice, MLLMs are often stuck in a dilemma between an instant decision with insufficient information~\citep{proactivellm} and prolonged observations with drastically increasing latency~\citep{mmduet2}. Secondly, online questions can arrive at any time, but the answer cues may already emerge in historical video content~\citep{ovobench}. This also raises a new concern that \emph{knowing when to answer}~\citep{egospeak} is no longer enough for online MLLMs.

\begin{figure*}[t]
    \centering
    \includegraphics[width=\linewidth]{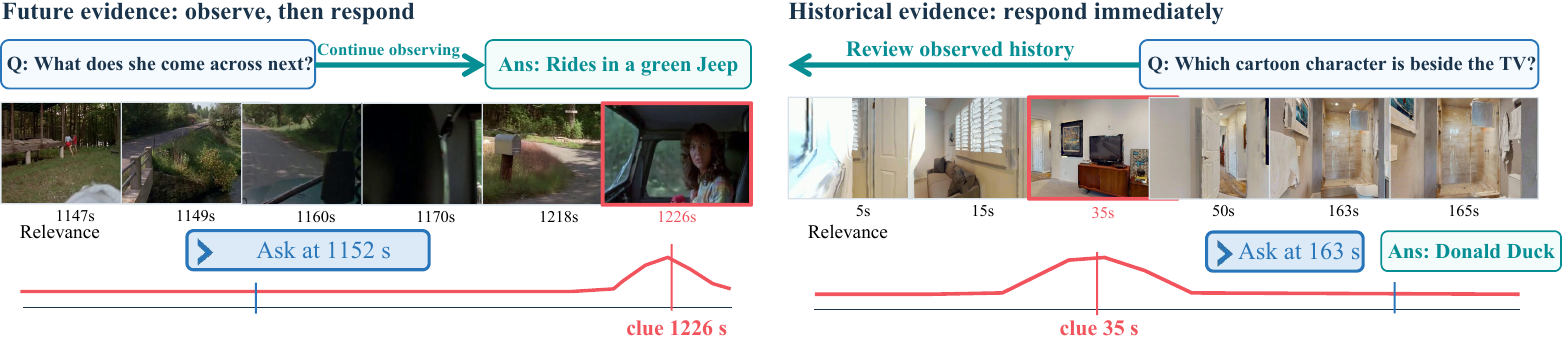}
    \vspace{-1.5cc}
    \caption[Illustration and comparison of the proposed CIAct.]{Illustration of the proposed CIAct. As a plug-and-play method, CIAct can help existing MLLMs to accomplish proactive response in terms of \emph{backward tracing}, \emph{real-time} or \emph{forward answering} in the online video scenario.}
    \label{fig:motivation}
    \vspace{-0.5cc}
\end{figure*}


To realize proactive response for MLLMs, one popular solution is to build dedicated datasets for SFT tuning. For instance, Streamo~\citep{streamo} and VideoChat3~\citep{videochat3} carefully collect a large number of examples for the proactive response tuning of MLLMs. In addition to the high cost of annotation and SFT tuning, this paradigm inevitably encounters increasing latency and overhead caused by the accumulated video frames under the online setting~\citep{videollmonline,streamo}. For instance, Streamo~\citep{streamo} uses the full-scale MLLM at each timestamp to predict model states based on accumulated video frames. There are also some attempts~\citep{fluxmem,querystream} conducted for training-free proactive response, which use a lightweight \emph{vision-language} (VL) model~\citep{clip} to trigger a response when substantial scene changes are detected. However, this content-change-based solution struggles to handle diverse online video interactions~\citep{querystream}, \emph{e.g.,} backward tracing. In this case, how to realize effective and efficient online MLLMs still remains an open problem.

In this paper, we propose a novel and training-free approach for the proactive response of MLLMs, termed \emph{Cumulative Information based Active response} (\textbf{CIAct}).
Unlike existing methods that typically define proactive response as a multi-class prediction task, CIAct formulates this target as a problem of \emph{cumulative information estimation}, \emph{i.e.}, letting the MLLM act like humans to decide when the received information is sufficient for MLLMs to answer. This reformulation can transform the costly online video modeling into independent steps of relevant information measurement and cumulative state estimation, thereby greatly saving the expenditure of proactive response. In practice, CIAct calibrates frame-query relevance by lightweight VL models~\citep{siglip2}, and accumulates it with a decayed \emph{cumulative sum} (CUSUM) function~\citep{cusum} for state estimation.
Moreover, CIAct is also equipped with a memory replay scheme to integrate answer cues appearing before and after the query, helping it better handle the diverse tasks of online video interaction. The overall process requires no training and can be plugged into existing MLLMs.

To validate CIAct, we apply it to LLaVA-OneVision-7B~\citep{llavaov} and Qwen3-VL-8B~\citep{qwen3vl} and conduct experiments on a set of streaming and offline video benchmarks~\citep{longvideobench,lvbench,videomme,mlvu}.
The experimental results not only demonstrate the superior performance and efficiency of CIAct over specifically tuned MLLMs and other methods, \emph{e.g.}, a +4.04\% improvement on OVO-Bench, but also confirm its great benefits for existing offline MLLMs. For instance, under the proactive response setting, CIAct helps LLaVA-OneVision save 27\% of video-watching time and improve its accuracy by 1.3\% on LVBench.

Overall, our main contributions are threefold:
\begin{itemize}
    \item We formulate the proactive response of MLLMs as a problem of cumulative information estimation, and propose a novel and training-free approach termed CIAct. 
    
    \item The proposed CIAct can apply lightweight VL models to estimate information accumulation without specific annotation or tuning, and adopts relevance-driven memory replay for fast online interaction, greatly reducing the cost of proactive response.
    
    \item The proposed CIAct not only yields new SOTA performance on streaming benchmarks, but also shows great benefits in offline video understanding.
\end{itemize}


\section{Related Work}
\label{sec:related_work}

\paragraph{Video Multimodal Large Language Models.}
Video multimodal large language models (Video-MLLMs) have evolved from video-specific extensions of image MLLMs to general-purpose models that jointly support images and videos. Their main principle is to convert sampled video frames into visual tokens and use them to condition an autoregressive language model. Most Video-MLLMs follow a common architecture consisting of a visual encoder, a temporal aggregation module or position encoding, a multimodal projector, and a large language model.~\citep{luo2024towards,luo2022towards} Early methods, such as Video-ChatGPT~\citep{videochatgpt} and Video-LLaVA~\citep{videollava}, adapt pretrained image encoders to video inputs, while recent models, including LLaVA-OneVision~\citep{llavaov}, Qwen2-VL~\citep{qwen2vl}, and VideoChat3~\citep{videochat3}, adopt unified visual representations and more flexible video tokenization. Their training generally follows two stages: vision-language alignment on image/video-text pairs, followed by multimodal instruction tuning on captioning, question-answering, and conversational data~\citep{videollava,llavaov,qwen2vl}. Despite their strong offline video understanding capabilities, these models usually assume that the complete video is available before inference. They sample and encode a fixed set of frames as a batch and generate an answer only after receiving the full visual context. Consequently, they cannot naturally update their state over an unbounded stream or autonomously determine when the observed evidence is sufficient for a response. Our work addresses this limitation by enabling existing Video-MLLMs to make proactive responses through training-free evidence accumulation.
\vspace{-0.5cc}
\paragraph{Proactive Responses in Online Video Streams.}
Existing approaches to proactive response can be broadly divided into streaming-MLLM, agent-based, and scene-based methods. Streaming-MLLM methods learn when to answer by predicting special tokens or discrete response states from online interaction data~\citep{videollmonline,streamo,videochat3,mmduet,mmduet2,proactvl}. However, they require additional annotation and tuning, while repeatedly processing accumulated video frames with an MLLM introduces increasing latency. Agent-based methods decouple response decisions from answer generation and use a lightweight model to decide whether to wait or answer at each timestamp~\citep{streambridge,dispider}. This design reduces decision costs but still relies on an additionally trained module for instantaneous state prediction. Scene-based methods provide a training-free alternative by triggering responses according to visual changes, query relevance, or information novelty~\citep{timechatonline,fluxmem,querystream,emgarde}. However, visual changes do not necessarily provide query-relevant information, making such rules difficult to handle diverse online interactions. In contrast, CIAct formulates proactive response as cumulative information estimation. It accumulates background-calibrated query relevance with a decayed CUSUM and responds once information is sufficient for answering.


\section{Preliminary}
\label{sec:preliminary}

Given a video stream $V$ and a question $Q$, \emph{proactive
response} requires the MLLM to determine when and
what to answer based on the observed content $V_{1:t}$, whose objective can be defined by
\begin{equation}
(\hat r_t,\hat y_t)
=\arg\max_{r,y}
\underbrace{P(r\mid V_{1:t},Q)}_{\text{Response decision}}
\underbrace{P(y\mid r,V_{1:t},Q)}_{\text{Answer generation}},
\label{eq:joint_response}
\end{equation}
where $r_t$ denotes the response decision at the $t$-th time step, and $y$ is the answer generated based on the observed video content $V_{1:t}$ for the question $Q$.

For the above objective, a direct solution is to let the MLLM $G(\cdot)$ be aware of the right moment to respond, and existing methods~\citep{dispider,streamo,videochat3} typically formulate it as a multi-class prediction of model states:
\begin{equation}
\begin{gathered}
r_t = G(V_{1:t}, Q),\\
\text{where  } r_t \in
\{\mathrm{Silence}, \mathrm{Standby}, \mathrm{Response}\}.
\end{gathered}
\label{eq:streaming_decision}
\end{equation}
Here, \emph{Silence}, \emph{Standby} and \emph{Response} are three states of \emph{no relevant evidence}, \emph{insufficient information} and \emph{sufficient evidence} for answering, respectively.

However, this definition requires dedicated training of MLLMs on carefully collected video examples with labor-intensive annotations.
Furthermore, even with time-window constraints~\citep{streammind,stride}, the long video streams also impose significant computation and memory overhead by the continuous processing of video frames in MLLMs.

There are also attempts at training-free active response for MLLMs~\citep{fluxmem,querystream}. Their main principle is to trigger the response by perceiving drastic video content changes, \emph{i.e.}, letting the model answer \emph{when the current video event concludes}:
\begin{equation}
r_t =
\begin{cases}
\mathit{Response},
& 1-\cos(V_{1:t-1},V_t)\geq\theta,\\
\mathit{Wait},
& \text{otherwise}.
\end{cases}
\label{eq:feature_trigger}
\end{equation}
Here, $\cos(V_{1:t-1},V_t)$ denotes the visual similarity
between the historical observations and the current frame,
and $\theta$ is the trigger threshold.
Although much more efficient, this solution struggles to accommodate the complex scenarios found in online interactions, \emph{e.g.}, cases where the model is required to provide an immediate response or review historical video frames.

In this paper, we aim to study the training-free proactive response of MLLMs from the perspective of \emph{cumulative information estimation}, targeting efficient and robust online video interactions.
\begin{figure*}[tbp]
    \centering
    \includegraphics[width=\linewidth]{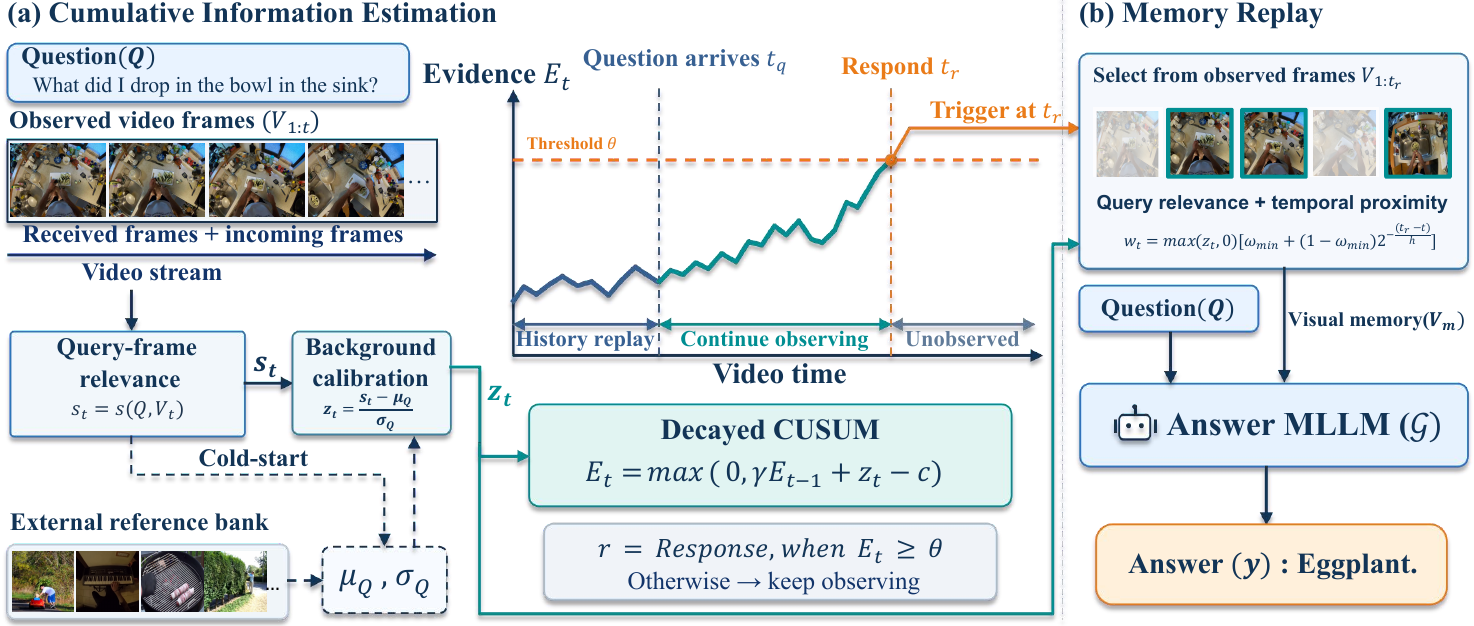}
    \caption{Overview of CIAct. CIAct helps existing MLLMs achieve proactive response via \emph{Cumulative Information Estimation} (a). Given the video stream, when a query arises, CIAct will use the CUSUM function to estimate the response state based on the query-frame relevance of received frames. When the cumulative state reaches the threshold, it suggests that relevant information is sufficient, so the response of MLLMs can be triggered. Otherwise, CIAct will continuously observe the upcoming frames. When responding, CIAct will conduct \emph{Memory Replay} (b) to select suitable video frames for MLLMs, thereby maintaining budgeted computation overhead. CIAct is a training-free approach that enables plug-and-play proactive response for existing MLLMs.}
    \label{fig:method_overview}
    \vspace{-0.5cc}
\end{figure*}

\section{Method}
\label{sec:method}


In this paper, we propose a novel and plug-and-play approach
for existing MLLMs towards efficient and effective
proactive response, termed
\emph{Cumulative-Information based Active response} (\textbf{CIAct}).

Different from existing methods, CIAct formulates proactive
response as a task of \emph{cumulative information estimation},
\emph{i.e.}, estimating whether sufficient query-related
information is perceived for answering. Thus, the objective
of Eq.~\ref{eq:joint_response} can be re-formulated by
\begin{equation}
\resizebox{0.9\columnwidth}{!}{$\displaystyle
(\hat r_t,\hat y_t)
=
\arg\max_{r,y}
\underbrace{
P\!\left(r\mid\mathcal E(V_{1:t},Q;\theta)\right)
}_{\text{Response decision}}
\underbrace{
P\!\left(y\mid r,\mathcal G(V_{1:t},Q)\right)
}_{\text{Answer generation}},
$}
\label{eq:ciact_objective}
\end{equation}
where $\mathcal E(\cdot)$ denotes the cumulative
estimation function, $\theta$ is the response threshold,
and $\mathcal G(\cdot)$ denotes the MLLM, while $r$ and $y$ represent the response decision and
generated answer, respectively.

To achieve the above objective, we adopt the
\emph{cumulative sum} (CUSUM) function~\citep{cusum} to model the query-relevant cumulative information state in video streams.
Specifically, CIAct updates its cumulative information
state $E_t$ at each timestamp by
\begin{equation}
E_t=\max\left(0,\gamma E_{t-1}+z_t-c\right),
\quad \text{with} \quad E_0=0.
\label{eq:decayed_cusum}
\end{equation}
Here, $\gamma\in(0,1]$ is a \emph{temporal decay} factor, and
$c\geq 0$ is a \emph{reference offset} that suppresses small deviations caused by the noisy VL alignment. The calibrated query--frame relevance $z_t$ is defined by
\begin{equation}
z_t=\frac{s_t-\mu_Q}{\sigma_Q},
\label{eq:calibrated_relevance}
\end{equation}
\providecommand{\NA}{\multicolumn{1}{c}{--}}
\providecommand{\NA}{\multicolumn{1}{c}{--}}
\begin{table*}[!t]
\caption{Performance comparison with existing methods on OVO-Bench.
 \emph{Frames} denotes the sampling frequency, and \emph{Input} denotes the maximum number of frames provided to the MLLM.
$\circ$, $\square$, and $\triangle$ denote the \emph{offline}, \emph{semi-online}, and \emph{proactive response} protocols.}
\label{tab:ovobench}
\vspace{-0.5cc}
\centering
\scriptsize
\setlength{\tabcolsep}{2pt}
\renewcommand{\arraystretch}{1.1}
\resizebox{\linewidth}{!}{%
\begin{tabular}{@{}lcc*{4}{r}@{\hspace{5pt}}*{7}{r}@{\hspace{5pt}}*{4}{r}@{\hspace{5pt}}r@{}}
\toprule
\textbf{Models} & \textbf{Frames} & \textbf{Input}
& \multicolumn{4}{c}{\textbf{Backward Tracing}}
& \multicolumn{7}{c}{\textbf{Real-Time Visual Perception}}
& \multicolumn{4}{c}{\textbf{Forward Act. Responding}}
& \textbf{Overall} \\
\cmidrule(lr){4-7}
\cmidrule(lr){8-14}
\cmidrule(lr){15-18}
& & &
EPM & HLD & ASI & Avg. &
ACR & ATR & OJR & STU & OCR & FPD & Avg. &
REC & CRR & SSR & Avg. & Avg. \\

\midrule
\multicolumn{19}{c}{\textit{Training-based Proactive Response MLLMs}} \\
\midrule

Flash-VStream-7B $\square$ & 1 FPS & 1 FPS
& 39.06 & 5.91 & 37.16 & 27.38
& 29.36 & 28.45 & 28.80 & 33.71 & 24.16 & 25.74 & 28.37
& 8.02 & 60.00 & \textbf{67.25} & 45.09 & 33.61 \\

VideoLLM-online-8B $\square$ & 2 FPS & 2 FPS
& 22.22 & 12.18 & 18.80 & 17.73
& 23.85 & 12.07 & 21.20 & 14.04 & 8.05 & 45.54 & 20.79
& \NA & \NA & \NA & \NA & \NA \\

Dispider-7B $\square$ & 1 FPS & 1 FPS
& 48.48 & 4.30 & 55.41 & 36.06
& 49.54 & 62.07 & 51.63 & 44.94 & 57.72 & 61.39 & 54.55
& 18.05 & 48.75 & 37.36 & 34.72 & 41.78 \\

TimeChat-Online-7B $\square$ & 1 FPS & 1 FPS
& 53.90 & 9.10 & 62.80 & 42.00
& 48.60 & 64.70 & 55.40 & 44.90 & 69.80 & 68.30 & 58.60
& 32.50 & 40.00 & 36.50 & 36.40 & 45.60 \\

Streamo-7B $\triangle$ & 1 FPS & 1 FPS
& 54.55 & \textbf{31.72} & 52.03 & 46.10
& 57.80 & 75.00 & \textbf{70.11} & 49.44
& \underline{79.19} & 64.36 & 65.98
& 29.96 & \textbf{83.33} & 51.03 & \textbf{54.77}
& \underline{55.61} \\

\midrule
\multicolumn{19}{c}{\textit{Training-free Proactive Response MLLMs}} \\
\midrule

StreamAgent-7B $\triangle$ & 1 FPS & 1 FPS
& 54.80 & \underline{25.80} & 58.10 & 41.70
& 53.20 & 63.60 & 58.70 & 53.90 & 71.20 & 67.30 & 61.30
& \underline{35.90} & 52.00 & 48.40 & 45.40 & 49.40 \\

QueryStream-7B $\square$ & 1 FPS & 1 FPS
& 54.20 & 8.60 & 63.50 & 42.10
& 47.70 & 70.70 & 57.60 & 46.60 & 74.50 & 71.30 & 61.40
& 33.20 & 40.80 & 43.10 & 39.03 & 47.51 \\

FluxMem-7B $\square$ & 1 FPS & 1 FPS
& \NA & \NA & \NA & \NA
& 59.60 & 70.70 & 63.00 & 53.40
& \textbf{81.20} & \textbf{75.20} & 67.20
& \NA & \NA & \NA & \NA & 53.30 \\

\midrule
\multicolumn{19}{c}{\textit{Backbone Baseline and CIAct}} \\
\midrule

Qwen3-VL-8B $\circ$ & 1 FPS & 1 FPS
& 55.60 & 12.90 & 63.50 & 44.00
& 59.60 & 73.30 & 58.70 & 57.30 & 69.80 & 71.30 & 65.00
& \textbf{37.70} & 40.40 & 60.80 & 46.30 & 51.77 \\


\quad + CIAct $\triangle$ & 1 FPS & 64
& \textbf{61.95} & 12.90 & \underline{66.22} & \underline{47.02}
& \textbf{62.39} & \underline{76.72} & \underline{69.57}
& \underline{60.11} & 78.52 & \underline{74.26} & \textbf{70.26}
& 25.93 & \underline{61.25} & \underline{63.28}
& \underline{50.15} & \textbf{55.81} \\

\bottomrule
\end{tabular}%
}
\vspace{-0.5cc}
\end{table*}
where $s_t$ denotes the raw relevance between question $Q$
and frame $V_t$, \emph{e.g.}, feature similarity, while $\mu_Q$ and $\sigma_Q$ denote the
query-specific \emph{background mean} and \emph{standard deviation},
respectively.

In principle, Eq.~\ref{eq:decayed_cusum} treats query-relevant information
as a positive deviation from the main content of a video
stream. Observations with $z_t>c$ contribute positive
increments, allowing individually weak but persistent
cues to be accumulated for proactive response.

Based on the cumulative information state, CIAct
determines the proactive response once the cumulative state reaches
the threshold:
\begin{equation}
r=\mathit{Response},
\quad \text{when} \quad
E_t\geq\theta.
\label{eq:response_trigger}
\end{equation}
For the second term of Eq.~\ref{eq:ciact_objective},
\emph{i.e.}, $P\!\left(y\mid r,\mathcal G(V_{1:t},Q)\right)$,
inputting all observed video frames $V_{1:t}$ into the MLLM will incur
rapidly increasing computational and memory costs as the
video proceeds. Restricting the input to a fixed-length
temporal window, however, may discard distant historical
evidence required for \emph{backward tracing} tasks
\citep{ovobench}, as discussed above.

To address this issue, we further introduce a \emph{memory replay} setting
that reduces the response cost while retaining
relevant video frames. Accordingly, the objective in
Eq.~\ref{eq:ciact_objective} is reformulated as
\begin{equation}
\resizebox{0.9\columnwidth}{!}{$\displaystyle
(\hat r_t,\hat y_t)
=
\arg\max_{r,y}
\underbrace{
P\!\left(r\mid\mathcal E(V_{1:t},Q;\theta)\right)
}_{\text{Response decision}}
\underbrace{
P\!\left(y\mid r,\mathcal G(V_m,Q)\right)
}_{\text{Answer generation}},
$}
\label{eq:ciact_memory_objective}
\end{equation}
where $V_m$ denotes the compact set of video frames
selected by CIAct from the observed video.

Overall, CIAct enables efficient and effective proactive
response for existing MLLMs without labor-intensive annotations
and expensive model tuning.
\vspace{-0.5cc}
\paragraph{Cold start of CIAct.}
The applied CUSUM function relies on a well-defined background distribution~\citep{cusum}.
Specifically, the background mean $\mu_Q$ and standard deviation
$\sigma_Q$ in Eq.~\ref{eq:calibrated_relevance} provide the reference statistics for quantifying the
deviation of each observation. In conventional settings, these
statistics are commonly estimated from historical data
before online detection.

However, for the proactive response of MLLMs, a question may arrive at the beginning of the online video, or the answer cues may appear before the question arrives. In this case, CIAct involves the \emph{cold-start} problem for its cumulative information estimation.

To address this issue, we use an external reference frame bank
$\mathcal{V}_{\mathrm{ref}}
=\{V_{\mathrm{ref}}^{1},\ldots,V_{\mathrm{ref}}^{M}\}$,
independent of the current video, and estimate $\mu_Q$ and
$\sigma_Q$ by
\begin{equation}
\begin{gathered}
\mu_Q=\frac{1}{M}\sum_{j=1}^{M}s(Q,V_{\mathrm{ref}}^{j}),\\
\sigma_Q=
\sqrt{\frac{1}{M}\sum_{j=1}^{M}
\left(s(Q,V_{\mathrm{ref}}^{j})-\mu_Q\right)^2}.
\end{gathered}
\label{eq:background_calibration}
\end{equation}
Here, $M$ is the number of reference frames.
Via Eq.~\ref{eq:background_calibration}, CIAct requires no
waiting for background samples from the current stream.
\begin{table*}[!t]
\caption{Comparison on offline video benchmarks. $\circ$ and $\triangle$ denote
the \emph{offline} and \emph{proactive response} protocols,
respectively. Under a strict \emph{proactive response} setting, our CIAct can even help obtain competitive or better performance with shorter viewing time. \mbox{1 FPS / 64} means that frames are sampled at 1 FPS to decide
when to respond, and up to 64 observed frames are fed to the model
for answer generation.}
\vspace{-0.5cc}
\label{tab:video_benchmarks_main}
\centering
\renewcommand{\arraystretch}{1.0}
\resizebox{\linewidth}{!}{%
\begin{tabular}{@{}lccccccccc@{}}
\toprule
\textbf{Models} & \textbf{Frames}
& \multicolumn{2}{c}{\textbf{LongVideoBench}}
& \multicolumn{2}{c}{\textbf{LVBench}}
& \multicolumn{2}{c}{\textbf{Video-MME}}
& \multicolumn{2}{c}{\textbf{MLVU}} \\
\cmidrule(lr){3-4}\cmidrule(lr){5-6}
\cmidrule(lr){7-8}\cmidrule(lr){9-10}
& & Score & Avg. viewed
& Score & Avg. viewed
& Score & Avg. viewed
& Score & Avg. viewed \\
\midrule

Dispider-7B $\circ$ & 1 FPS
& 55.0 & 100\%
& 41.3 & 100\%
& 57.2 & 100\%
& 61.7 & 100\% \\

\quad + Proactive Evaluation $\triangle$ & 1 FPS
& 48.5 & 30\%
& 34.6 & 2\%
& 49.7 & 19\%
& 57.1 & 16\% \\

\addlinespace[3pt]

TimeChat-Online-7B $\circ$ & 1 FPS
& 57.7 & 100\%
& 43.1 & 100\%
& 62.5 & 100\%
& 65.4 & 100\% \\

\quad + Proactive Evaluation $\triangle$ & 1 FPS
& 52.2 & 27\%
& 35.3 & 8\%
& 54.4 & 14\%
& 56.7 & 6\% \\

\addlinespace[3pt]

FluxMem-7B $\circ$ & 1 FPS
& 61.1 & 100\%
& 42.5 & 100\%
&65.3 & 100\%
& 73.1 & 100\% \\

\quad + Proactive Evaluation $\triangle$ & 1 FPS
& 44.4 & 71\%
& 28.8 & 34\%
& 49.7 & 61\%
& 53.5 & 79\% \\

\addlinespace[3pt]

VideoChat3-4B $\circ$ & 1 FPS
& 62.2 & 100\%
& 55.0 & 100\%
& 68.5 & 100\%
& 74.5 & 100\% \\

\quad + Proactive Evaluation $\triangle$ & 1 FPS / 64
& 51.8 & 86\%
& 36.0 & 91\%
& 51.1 & 93\%
& 57.5 & 84\% \\

\midrule
\multicolumn{10}{c}{\textit{Backbone Baselines and CIAct}} \\
\midrule

LLaVA-OneVision-7B $\circ$ & 64
& 58.3 & 100\%
& 41.0 & 100\%
& 58.9 & 100\%
& 67.7 & 100\% \\

\quad + CIAct $\triangle$ & 1 FPS / 64
& 58.3 & 79\%
& 42.3 & 73\%
& 57.5 & 81\%
& 67.8 & 88\% \\


\addlinespace[3pt]

Qwen3-VL-8B $\circ$ & 64
& 63.1 & 100\%
& 43.8 & 100\%
& 67.6 & 100\%
& 71.0 & 100\% \\

\quad + CIAct $\triangle$ & 1 FPS / 64
& 62.2 & 79\%
& 44.2 & 73\%
& 63.5 & 81\%
& 70.9 & 88\% \\


\bottomrule
\end{tabular}%
}
\vspace{-0.5cc}
\end{table*}



\vspace{-0.5cc}
\paragraph{Visual Memory Recall.}
\label{sec:memory_recall}
To reduce the number of input video frames and retain proper and relevant coverage of past information, we further introduce a memory-replay design.

Let $t_r$ denote the time step
at which the model decides to respond.
For each observed frame $V_t$, where $t\leq t_r$, we compute its
memory weight by jointly considering its query relevance and
temporal proximity to the response time via a \emph{time-decay weighting} function~\citep{ding2005time}:
\begin{equation}
w_t=\max(z_t,0)
\left[
\omega_{\min}+(1-\omega_{\min})2^{-(t_r-t)/h}
\right],
\label{eq:memory_weight}
\end{equation}
where $h>0$ denotes the temporal \emph{half-life}
that controls how quickly the weight decreases with the distance
from the response time $t_r$, and $\omega_{\min}\in[0,1]$
specifies the minimum temporal weight. Consequently, the temporal
weight equals $1$ at $t_r$ and gradually approaches
$\omega_{\min}$ for earlier frames.

Based on Eq.~\ref{eq:memory_weight}, we can select up to $K$ frames with the highest weights and
arrange them in temporal order to form the visual memory
$V_m$:
\begin{equation}
V_m=\operatorname{TopK}_{V_t\in V_{1:t_r}}(w_t).
\label{eq:memory_answer}
\end{equation}
By selecting frames according to these weights, we can effectively use the observed evidence while reducing the computational cost of decoding.
\vspace{-0.5cc}
\paragraph{Cases of online video interaction.}
\label{par:ciact_online}
In practice, the applications of CIAct can be categorized into two main types. The first one is the commonly used \textbf{\emph{streaming} setting}~\citep{ovobench}, where a question can arrive at any time step and the tasks include \emph{backward}, \emph{real-time} and \emph{forward} question answering.
For this setting, considering that the question arrives at the $t$-th step, CIAct first reviews all historical video frames and obtains the current state $E_t$. If $E_t$ is large enough for a response, CIAct will have the MLLM immediately answer the question with the selected memory $V_m$. Otherwise, CIAct will continue to watch the video and update $E_t$.

The other one is \textbf{\emph{watching video with questions}}. Under this setting, the question is given at the beginning of the video, \emph{i.e.}, the $0$-th step, and CIAct continuously evaluates the incoming video frames under online settings until sufficient information is accumulated for a response. This setting is also the one that our paper advocates, which can reduce the overhead of common offline video understanding under online settings, \emph{i.e.}, without needing to watch the entire video for question answering.
The detailed implementation of CIAct is provided in Sec.~\ref{sec:experimental_setup} and the Appendix.

\section{Experiments}

\subsection{Experimental Settings}
\label{sec:experimental_setup}

\paragraph{Benchmarks and Metrics.}
We first evaluate our CIAct against existing methods on the streaming
benchmark OVO-Bench~\citep{ovobench}, which covers three task categories including
\emph{backward tracing}, \emph{real-time perception}, and
\emph{forward active response}. We report the score of each category
and the overall score.
To further validate the proactive response ability, we also conduct experiments on four offline video benchmarks:
LongVideoBench~\citep{longvideobench}, LVBench~\citep{lvbench},
Video-MME~\citep{videomme}, and MLVU~\citep{mlvu}.
In addition to accuracy, we report the \emph{average fraction of video
viewed} (Avg. Viewed) on these benchmarks to evaluate timeliness.

\vspace{-0.5cc}
\paragraph{Compared Methods.}
 We compare CIAct with two categories of methods, including training-based streaming MLLMs and training-free approaches. The training-based methods include Flash-VStream~\cite{flashvstream}, VideoLLM-online~\cite{videollmonline}, Dispider~\cite{dispider}, TimeChat-Online~\cite{timechatonline}, and Streamo~\cite{streamo}, while the training-free methods include StreamAgent~\cite{streamagent}, QueryStream~\cite{querystream}, and FluxMem~\cite{fluxmem}.

\vspace{-0.5cc}
\paragraph{Evaluation Protocols.}
The evaluation protocols of the compared methods fall into three types. The first one is the \textbf{offline} protocol, \emph{i.e.}, providing the entire streaming video for answering, which is mainly used for offline MLLMs such as Qwen3-VL~\citep{qwen3vl}.
The second one is what we call the \textbf{semi-online} protocol. This protocol provides the response time, and the model only needs to consider what to answer given the observed videos; it is widely used for methods focusing on streaming video compression~\citep{flexmem,casualmem}. The last one is the most rigorous \textbf{proactive response} protocol, where both response time and answer content are decided by the model itself, \emph{e.g.}, Streamo~\citep{streamo}. In this paper, all experiments of our CIAct follow the proactive response protocol, including the tests on offline benchmarks.
\vspace{-0.5cc}
\paragraph{Implementation Details.}
We use LLaVA-OneVision-7B~\citep{llavaov} and Qwen3-VL-8B~\citep{qwen3vl} as the base MLLMs of CIAct. 
In addition, we use SigLIP2~\citep{siglip2}
to compute query--frame relevance.
The 16K reference video frames used in Eq.~\ref{eq:background_calibration} are sampled from LLaVA-Video~\citep{llava-video}. Videos are processed at 1 FPS,
and up to 64 observed frames are selected for answer generation.
Across all experiments, we set the reference offset to
$c=0.10$ and the temporal decay factor to $\gamma=0.95$.
The response threshold and temporal factors
are specified for each evaluation, and more details are provided in the Appendix.




\subsection{Quantitative Analysis}
\label{sec:main_results}

\paragraph{Comparison on the streaming benchmark.}

We first compare our CIAct to existing streaming MLLMs and methods on the OVO-Bench in Tab.~\ref{tab:ovobench}. The first observation is that advanced streaming MLLMs achieve notable progress on all categories of streaming video understanding, mainly owing to the curation of fine-grained proactive response examples. For example, Streamo~\citep{streamo} achieves an overall score of 55.61\% after being tuned by 465K proactive response examples. We can also observe that, while training-free methods generally present competitive results, their primary advantages lie in real-time perception and backward tracing, which are often evaluated under the semi-online setting as mentioned above. For example, QueryStream~\citep{querystream} achieves 61.40\% on real-time perception but only 39.03\% on forward active responding. In contrast, our CIAct achieves strong results across all splits using the most rigorous proactive response protocol. Specifically, on forward active responding, CIAct achieves 50.15\%, outperforming QueryStream by 11.12 percentage points and the strongest training-free baseline, StreamAgent, by 4.75 percentage points. Moreover, CIAct achieves an overall score of 55.81\%, slightly outperforming Streamo at 55.61\% without dedicated training. Considering its training-free setup, these results demonstrate the effectiveness of CIAct.

\begin{table}[!t]
\centering
\caption{Ablation Study on CUSUM. Values in parentheses denote
the average fraction of video viewed. \emph{Temp. decay}
denotes the temporal decay factor. All settings use 1 FPS sampling and up to 64 frames as input.
$\star$ marks our final configuration.}
\vspace{-0.5cc}
\label{tab:ablation_cusum}

\setlength{\tabcolsep}{8pt}
\renewcommand{\arraystretch}{1.1}

\begin{tabular}{@{}lcc@{}}
\toprule
\textbf{Setting}
& \textbf{LongVideoBench}
& \textbf{MLVU} \\
\midrule
\multicolumn{3}{c}{\textit{Accumulation Design}} \\
\midrule

Direct threshold & 47.5 (15\%) & 56.2 (26\%) \\
CUSUM & 51.1 (37\%) & 56.1 (31\%) \\
\quad + Cold start & 54.6 (34\%) & 58.6 (28\%) \\
\quad + Temp. decay & 52.6 (43\%) & 58.0 (40\%) \\
\quad + Both$^{\star}$ & 58.3 (79\%) & 67.8 (88\%) \\

\midrule
\multicolumn{3}{c}{\textit{Response Threshold}} \\
\midrule

$\theta=50$ & 57.3 (60\%) & 65.5 (72\%) \\
$\theta=70^{\star}$ & 58.3 (79\%) & 67.8 (88\%) \\
$\theta=90$ & 58.4 (92\%) & 68.2 (95\%) \\

\bottomrule
\end{tabular}
\end{table}
\begin{table}[!t]
\centering
\caption{Ablation Study on Memory Replay.
Values in parentheses denote the average fraction of video viewed. $\star$ marks our final configuration.}
\vspace{-0.5cc}
\label{tab:ablation_memory}
\setlength{\tabcolsep}{8pt}
\renewcommand{\arraystretch}{1.1}
\begin{tabular}{@{}lcc@{}}
\toprule
\textbf{Setting}
& \textbf{OVO-Bench}
& \textbf{LongVideoBench} \\
\midrule
Uniform Sampling & 53.2 & 57.1 (79\%) \\
\midrule[0.25pt]
Temporal Only & 54.2 & 52.7 (79\%) \\
Relevance Only & 52.6 & 58.0 (79\%) \\
Both$^{\star}$ & 54.4 & 58.3 (79\%) \\
\bottomrule
\end{tabular}
\vspace{-1cc}
\end{table}

\stepcounter{footnote}
\edef\refbankoverheadfn{\number\value{footnote}}

\begin{figure}[t]
    \centering

    \includegraphics[width=\linewidth]{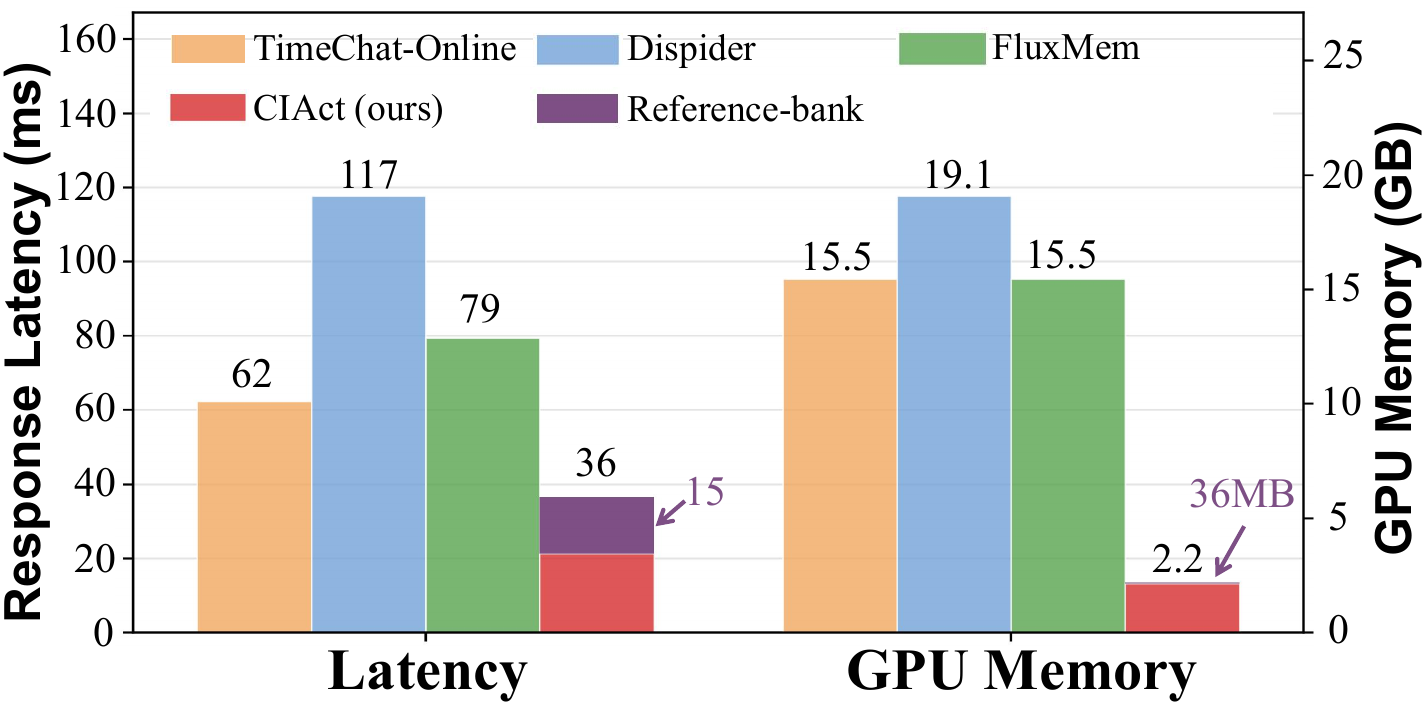}
    \vspace{-1.5cc}
    \caption[Comparison of response latency and GPU memory overhead.]{
        Comparison of response latency and GPU memory during the decision stage with
        existing methods. Purple denotes the additional overhead of CIAct's reference
bank\protect\hyperlink{fn:refbank-overhead}{\textsuperscript{\refbankoverheadfn}}.}
    \label{fig:decision_latency}
    \vspace{0.5cc}

    \includegraphics[width=\linewidth]{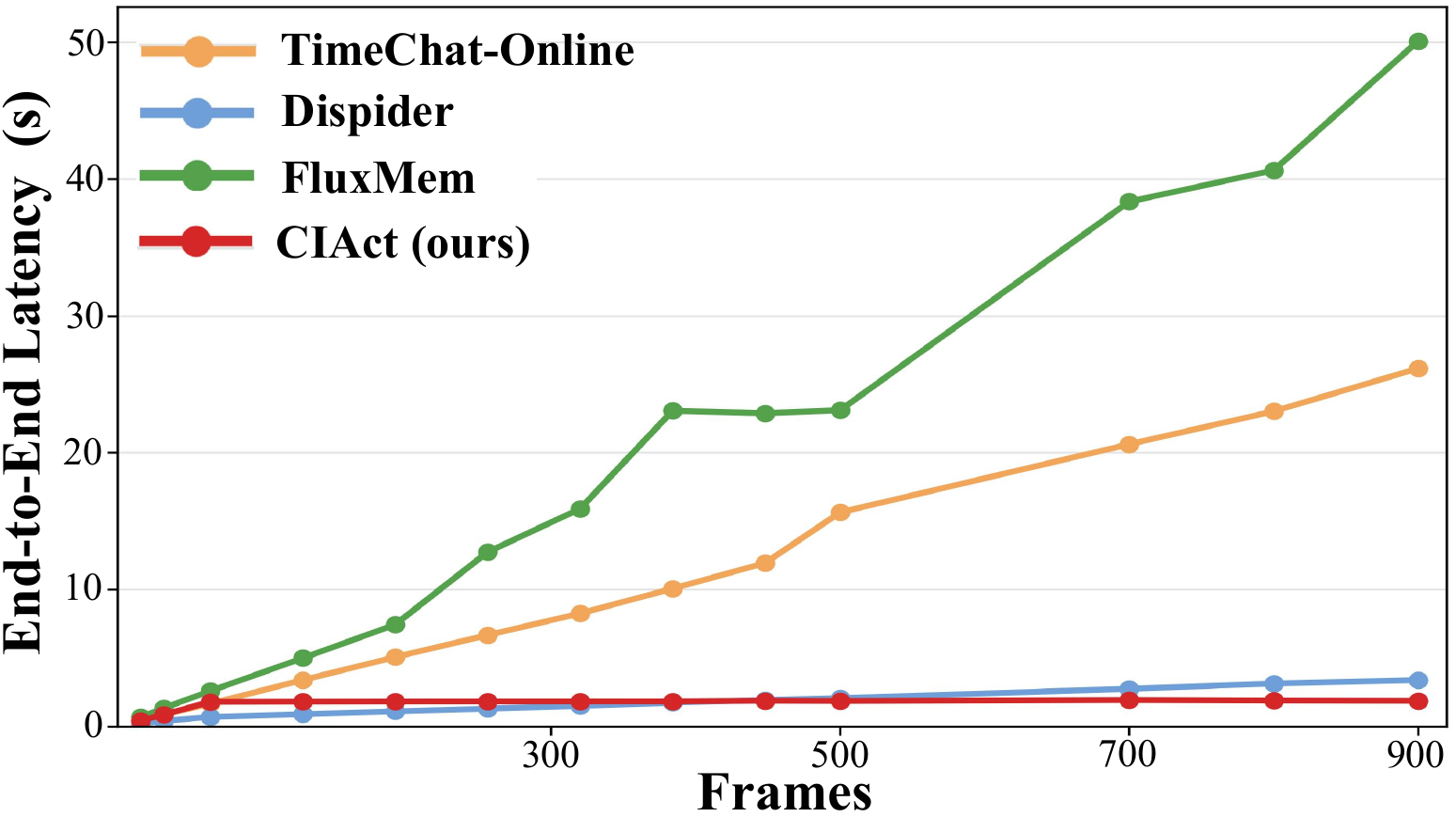}
    \vspace{-1.5cc}
    \caption{End-to-end latency of different methods \emph{w.r.t.} the
        number of frames. Here, CIAct is plugged into LLaVA-OneVision-7B,
        which maintains low latency as the number of frames increases.}
    \label{fig:response_latency}
    \vspace{-1cc}
\end{figure}
\footnotetext[\value{footnote}]{\protect\hypertarget{fn:refbank-overhead}{%
   CIAct uses the reference bank to perform background calibration only once per query, adding 15 ms of latency and 36 MB of GPU memory.}}

\vspace{-0.5cc}
\paragraph{Proactive Comparison on Offline Benchmarks.}

We further evaluate whether proactive response can reduce video observation while preserving answer quality in Tab.~\ref{tab:video_benchmarks_main}. The compared streaming models often suffer substantial accuracy drops under proactive evaluation. For instance, on LVBench, FluxMem views only 34\% of the video, but its score drops by 13.7 points. VideoChat3 also loses accuracy despite viewing most of the video. This suggests that viewing time alone does not indicate whether sufficient evidence is available for answering. CIAct estimates when relevant evidence has accumulated and retains useful frames for answer generation. On LVBench, it improves both backbone scores while viewing less video. These results not only support CIAct's proactive response capability, but also suggest its potential for efficient online video interaction while largely preserving answer quality.

\begin{figure*}[!t]
\centering
\includegraphics[width=\linewidth]{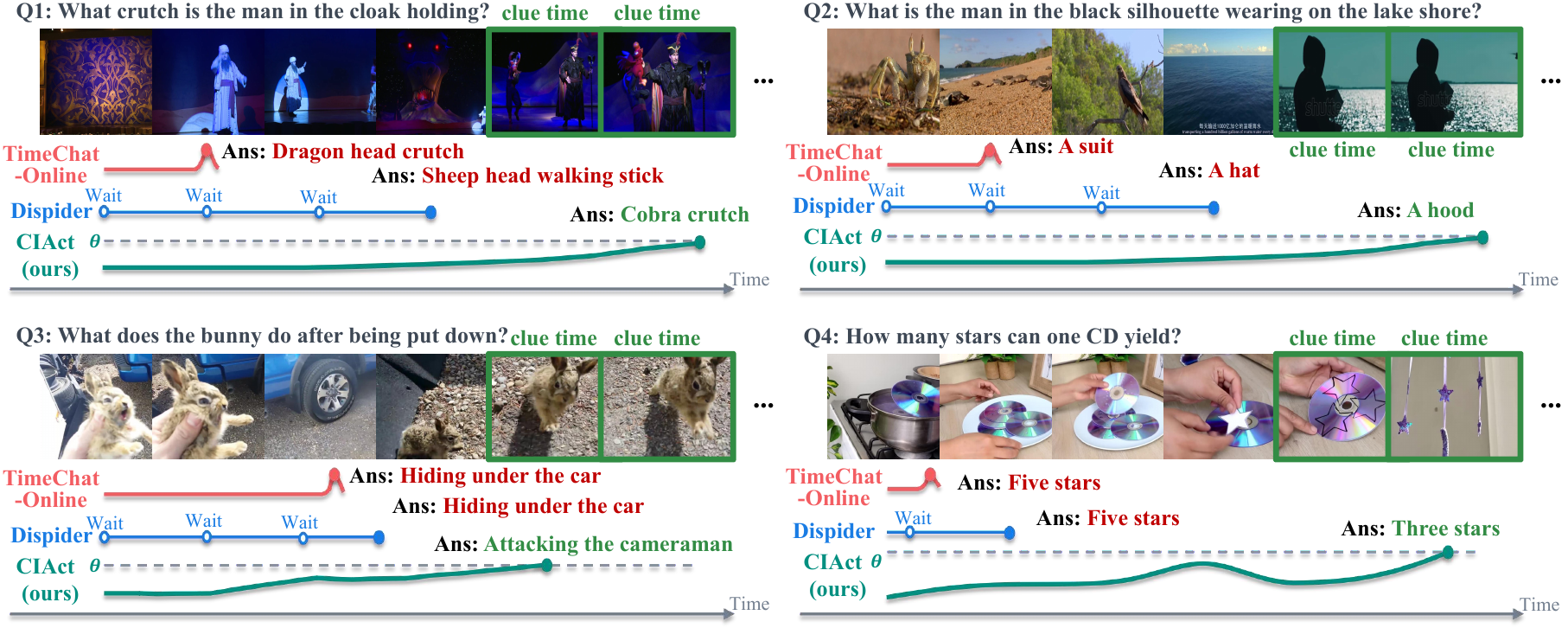}
\vspace{-1cc}
\caption{Visualized proactive responses of CIAct and the compared methods. The base MLLM used is LLaVA-OneVision-7B. Green boxes mark frames containing sufficient answer cues. In comparison, CIAct excels at deciding the right time to respond and selecting relevant frames for answering via cumulative information estimation, highlighting its advantages as a plug-in design for video-MLLMs.}
\label{fig:case_study}
\end{figure*}

\paragraph{Ablation Study.}
\label{sec:ablation_studies}
We first ablate the accumulation designs and the response threshold of CUSUM in Tab.~\ref{tab:ablation_cusum}. 
We can see that direct threshold, which relies on single-step estimation without evidence accumulation, achieves only 47.5 on LongVideoBench after viewing 15\% of the video. In contrast, CUSUM effectively addresses this limitation by accumulating evidence across frames. The cold-start design in CIAct provides a background reference for the current query, \emph{e.g.}, +3.5 points on LongVideoBench. 
The temporal decay factor is also important for CUSUM. In addition to the performance gains, this setting can prevent early and noisy relevance signals from being indefinitely accumulated.
These results show that CIAct's performance gains stem from progressive evidence accumulation rather than simply delaying responses.

We further examine the response threshold in the second block of Tab.~\ref{tab:ablation_cusum}. We can observe that a higher threshold increases viewing time but does not necessarily yield substantial gains. For instance, increasing $\theta$ from 70 to 90 raises the viewed fraction from 79\% to 92\%, with only a 0.1-point gain on LongVideoBench. Overall, these results highlight the importance of balancing accuracy and viewing time.

We then ablate the memory replay design in Tab.~\ref{tab:ablation_memory}. Temporal proximity retains recent cues for response triggering, performing better on streaming tasks~\citep{simplebaseline} but suffering on offline benchmarks, \emph{e.g.}, achieving only 52.66\% on LongVideoBench. In contrast, query relevance performs better on offline benchmarks by preserving evidence from earlier events. By combining both factors, CIAct achieves strong performance on both streaming and offline benchmarks, demonstrating their complementary benefits.

\vspace{-0.5cc}
\paragraph{Efficiency Analysis.}
\label{sec:efficiency_analysis}

From Fig.~\ref{fig:decision_latency}, it can be seen that our CIAct
has much lower decision latency and GPU memory usage during the decision stage than TimeChat-Online~\citep{timechatonline},
Dispider~\citep{dispider}, and FluxMem~\citep{fluxmem}.
As introduced above, the task definition in Eq.~\ref{eq:calibrated_relevance} of CIAct enables it to use a lightweight VL model, \emph{e.g.}, SigLIP2, to independently measure query-frame information for response state estimation, rather than using all historical frames. Specifically, the external reference bank requires only a one-time calibration latency of 15 ms. After this initialization, the per-frame processing latency is only 21 ms, demonstrating that background calibration incurs minimal computational overhead.

We further compare the efficiency of CIAct with other streaming methods in Fig.~\ref{fig:response_latency}. Benefiting from the memory replay mechanism, CIAct maintains a stable visual input length for MLLMs, preventing the inference latency from increasing with video length. As a result, CIAct achieves low end-to-end latency compared with other streaming methods, \emph{e.g.}, TimeChat-Online,  especially as the number of observed frames continues to grow.
Overall, these results show that CIAct can greatly reduce the proactive response costs of MLLMs while preserving strong capabilities.
\vspace{0.5cc}
\subsection{Qualitative Analysis}

\label{sec:case_study}
We further compare the proactive responses of TimeChat-Online, Dispider, and CIAct on the same video stream, as shown in Fig.~\ref{fig:case_study}. TimeChat-Online relies on visual feature changes between adjacent frames to trigger responses, and therefore tends to answer prematurely when an irrelevant scene transition occurs. Dispider uses a trained lightweight decision module to determine whether the current video clip supports an answer. However, it responds only after an explicit local cue appears and lacks the ability to accumulate weak evidence from earlier frames. In contrast, CIAct ignores the irrelevant scene transition and accumulates question-relevant evidence across frames with CUSUM, triggering a response only when the accumulated evidence becomes sufficient. For example, in Q3 and Q4, CIAct correctly identifies the bunny's subsequent action and the final number of stars by continuing to accumulate relevant evidence. These examples show that CIAct determines when to respond based on accumulated question-relevant information, rather than a single visual change or an instantaneous state prediction.


\section{Conclusion}
In this paper, we propose a training-free and plug-and-play approach termed CIAct that enables existing MLLMs to respond proactively in online video interaction. 
CIAct formulates proactive response as cumulative information estimation, using lightweight vision-language models to determine when sufficient query-relevant evidence has been accumulated. 
Furthermore, it introduces a relevance-driven memory replay scheme that integrates answer cues before and after the query to support diverse online QA tasks.
Extensive experiments demonstrate that CIAct outperforms existing proactive response methods while reducing response costs, and benefits offline MLLMs by improving accuracy and shortening video-watching time.

{\small
\bibliography{main}
\bibliographystyle{ieeenat_fullname}
}


\clearpage
\appendix
\end{document}